%% file: 0_main.tex
\documentclass[10pt,twocolumn,letterpaper]{article}
\PassOptionsToPackage{table}{xcolor}
\usepackage[final]{cvpr}
\input{math_commands.tex}

\input{1_macros}

\usepackage{stfloats} %
\colorlet{dusty-wine}{dusty_wine}
\definecolor{cvprblue}{rgb}{0.21,0.49,0.74}
\usepackage[pagebackref,breaklinks,colorlinks,allcolors=cvprblue]{hyperref}
\def\confName{CVPR}
\def\confYear{2027}

\title{CrashTransfer: Evaluating Autonomous Vehicle Safety \\ with Dashcam Crash-Conditioned World Models}

\author{
Kensuke Nakamura\textsuperscript{1}\thanks{Work done during an internship at NVIDIA. \\ Data Release:
\url{https://huggingface.co/datasets/nvidia/PhysicalAI-Autonomous-Vehicles-Halos-Scenario-Transfer}} \quad
Wenhao Ding\textsuperscript{2} \quad
Ran ``Thomas'' Tian\textsuperscript{2} \quad
Apoorva Sharma\textsuperscript{2} \quad \\
Karen Leung\textsuperscript{3} \quad 
Boris Ivanovic\textsuperscript{2} \quad
Marco Pavone\textsuperscript{2,4} \quad
Andrea Bajcsy\textsuperscript{1} \quad
Sushant Veer\textsuperscript{2}\\[0.5em]
{\small \textsuperscript{1}Carnegie Mellon University \qquad
\textsuperscript{2}NVIDIA} \qquad
{\small \textsuperscript{3}University of Washington \quad
\textsuperscript{4}Stanford University}
\\[0.3em]
{\ttfamily\small \{kensuken,abajcsy\}@cmu.edu \quad kymleung@uw.edu} \\
{\ttfamily\small \{wenhaod, rant, apoorvas, bivanovic, mpavone, sveer\}@nvidia.com}}

\begin{document}

\makeatletter
\let\@oldmaketitle\@maketitle%
\renewcommand{\@maketitle}{\@oldmaketitle%
\centering
\vspace{-0.3in}
\includegraphics[width=\textwidth]{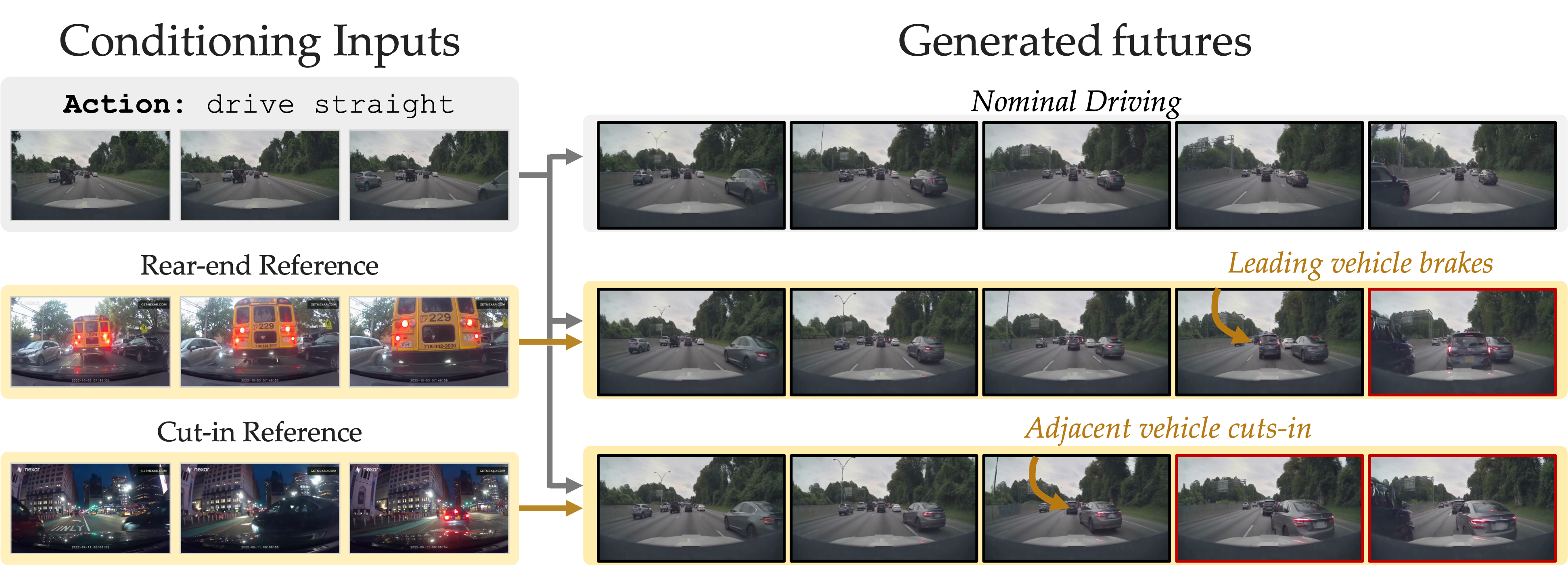}
\captionof{figure}{\textbf{CrashTransfer transfers unsafe interactions from dashcam footage into fleet driving scenes.} Given a shared observation history, our reference-conditioned world model generates unsafe futures guided by dashcam crash videos \citep{nexar2025dashcamcollisionprediction}. Different references elicit rear-end conflicts and non-ego cut-ins in the same scene, despite references having differences in viewpoint, lighting, and actor appearance.}
\label{fig:front}
\vspace{-0.1in}
\bigskip}
\makeatother
\maketitle

\begin{abstract} 
Assessing the safety of autonomous driving policies requires evaluation in realistic scenarios with exposure to crashes and near-misses that are undesirable to collect at scale with production vehicle fleets. Physics-based simulation offers controlled, repeatable evaluation, but its usefulness depends on realistic models of surrounding-agent behavior. Driving world models can learn such behavior directly from observation data, yet models trained primarily on nominal driving often fail to reliably produce safety-critical interactions. We introduce CrashTransfer, a framework that leverages unstructured dashcam crash footage to construct reusable safety-critical driving scenarios for evaluation in physics-based simulation. Our core contribution is a reference-conditioned video world model that transfers unsafe interactions from naturalistic dashcam footage into counterfactual continuations of initially safe fleet driving scenes. An agentic reconstruction procedure then recovers trajectories from the generated videos and constructs simulator-ready driving logs. Replaying the recovered non-ego trajectories enables closed-loop evaluation of different policies against the same surrounding-agent behavior. In closed-loop log-replay evaluation, we deploy 11 driving policies and reveal that even the safest policies incur collisions in 18.4\% of our generated scenarios. Our results establish a practical route from naturalistic failure videos to reusable scenarios for 
closed-loop safety benchmarking.
\end{abstract}

\input{sections/1_intro_v1}

\input{sections/2_related_work}

\input{sections/3_world_model}

\input{sections/4_experiments}

\input{sections/5_policy_evaluation}

\input{sections/6_conclusion}

{
\small
\bibliographystyle{ieeenat_fullname}
\bibliography{references}
}

\clearpage
\appendix
\nolinenumbers
\maketitlesupplementary
\input{sections/7_appendix}

\end{document}

%% file: math_commands.tex
\usepackage{amsmath,amsfonts,bm}

\def\eqref#1{equation~\ref{#1}}

\def\1{\bm{1}}

\DeclareMathAlphabet{\mathsfit}{\encodingdefault}{\sfdefault}{m}{sl}
\SetMathAlphabet{\mathsfit}{bold}{\encodingdefault}{\sfdefault}{bx}{n}

%% file: 1_macros.tex
\usepackage{xcolor}
\usepackage{moreverb,url}
\usepackage{xspace}
\usepackage{amssymb}
\usepackage{amsmath}
\usepackage{amsbsy}
\usepackage{bbm}
\usepackage{dsfont}
\usepackage{soul}
\usepackage{wrapfig}
\usepackage{booktabs} %
\usepackage{algorithm}
\usepackage{algpseudocode}

\usepackage{subfiles}
\usepackage{csquotes}

\usepackage{array}
\usepackage{makecell}

\usepackage{multirow}
\usepackage{graphicx}
\usepackage[table]{xcolor}
\usepackage{bm,upgreek}
\usepackage{fvextra}

\DefineVerbatimEnvironment{EvalPrompt}{Verbatim}{
  fontsize=\scriptsize,
  frame=none,
  xleftmargin=2em,
  breaklines=true,
  breakanywhere=true,
  breaksymbolleft={},
  breaksymbolright={}
}
\usepackage{booktabs}
\usepackage{tabularx}
\usepackage{array}

\newcommand\BibTeX{{\rmfamily B\kern-.05em \textsc{i\kern-.025em b}\kern-.08em
T\kern-.1667em\lower.7ex\hbox{E}\kern-.125emX}}

\definecolor{wine}{RGB}{204, 0, 102}
\definecolor{magenta_wine}{RGB}{158, 44, 143}
\definecolor{dusty_wine}{RGB}{143, 59, 101}
\definecolor{ocean}{RGB}{13, 121, 202}
\definecolor{light_ocean}{RGB}{18, 178, 235}
\definecolor{dark_ocean}{RGB}{10, 89, 148}
\definecolor{grey}{RGB}{170, 170, 170}
\definecolor{light-grey}{RGB}{220, 220, 220}
\definecolor{dark_gray}{rgb}{0.2, 0.2, 0.2} 
\definecolor{med-grey}{rgb}{0.3, 0.3, 0.3} 
\definecolor{med-grey-two}{rgb}{0.5, 0.5, 0.5} 
\definecolor{med-dark-grey}{rgb}{0.25, 0.25, 0.255} 
\definecolor{grape}{RGB}{112,48,160}
\definecolor{aqua}{RGB}{52,172,139}
\definecolor{dark_aqua}{RGB}{35,115,93}
\definecolor{dark_orange}{RGB}{216,92,0}
\definecolor{vibrant_orange}{RGB}{250, 160, 26}
\definecolor{vibrant_blue}{RGB}{14, 120, 255}
\definecolor{vibrant_pink}{RGB}{255, 0, 104}
\definecolor{dark_red}{RGB}{122, 0, 0}
\definecolor{dark_green}{RGB}{0, 92, 34}
\definecolor{dusty_blue}{RGB}{77, 91, 128}
\definecolor{dark_brown}{RGB}{125, 54, 36}

\newcommand{\para}[1]{\medskip\noindent\textbf{#1. }}

\newcommand{\scoreci}[2]{%
  \shortstack{#1\\{\scriptsize[#2]}}%
}

\usepackage{annotate-equations}

\usepackage{fontawesome5}

\usepackage{xcolor}
\definecolor{trainable}{HTML}{B45309}
\definecolor{frozen}{HTML}{64748B}
\newcommand{\trained}[1]{{\color{trainable}#1}}

\newcommand{\ohist}{\textbf{o}^{\text{hist}}}

\newcommand{\cond}{\textbf{z}}

\newcommand{\nexar}{\mathcal{D}_{\text{unsafe}}}
\newcommand{\pai}{\mathcal{D}_{\text{safe}}}

\newcommand{\ac}{\textbf{a}}

\newcommand{\vavam}{\textbf{VaVAM}}
\newcommand{\simwam}{\textbf{SimWAM}}
\newcommand{\qwendrive}{\textbf{Qwen-Drive}}
\newcommand{\drivewam}{\textbf{DriveWAM}}
\newcommand{\badas}{\textbf{BADAS 3.0}}
\newcommand{\aOld}{\textbf{Alpamayo 1.5}}
\newcommand{\aSuper}{\textbf{Alpamayo 2 Super}}
\newcommand{\aEdge}{\textbf{Alpamayo 2 Edge}}

\newcommand{\base}{\textcolor{black}{\textbf{Base}}}
\newcommand{\fullft}{\textcolor{med-grey-two}{\textbf{FullFT}}}
\newcommand{\attnLora}{\textcolor{dark_aqua}{\textbf{Attn.LoRA}}}
\newcommand{\noMLP}{\textcolor{dark_ocean}{\textbf{NoMLP}}}
\newcommand{\ours}{\textcolor{dark_orange}{\textbf{Ours}}}

%% file: sections/1_intro_v1.tex
\section{Introduction}

Reliable safety evaluation is essential before deploying autonomous vehicles alongside human road users. Such evaluation must reveal how a driving policy responds to rare but dangerous interactions, such as an aggressive cut-in or a leading vehicle suddenly braking. Testing these responses requires realistic, reproducible safety-critical scenarios and the ability to render each policy’s high-dimensional sensor observations as its trajectory evolves, enabling comparisons of how different policies respond to the same hazards.

Constructing such an evaluation is difficult. Simulating realistic closed-loop interactions requires models of how surrounding agents behave and respond to the ego vehicle, including during long-tail safety-critical events. Log-replay simulation avoids this modeling challenge by replaying recorded non-ego trajectories while allowing the ego policy to act on simulator-rendered observations. However, its coverage is limited to the interactions captured in the source logs, which predominantly contain nominal driving. Expanding this coverage through fleet data collection is difficult and undesirable: crashes and near-misses are rare, and deliberately inducing them with a fleet vehicle may cause the very harm that safety evaluation seeks to prevent.

Yet naturalistic recordings of these traffic accident events already exist in the wild. Crowd-sourced dashboard camera (dashcam) footage captures crashes and near-misses across diverse driving conditions and POVs, offering a rich source of unsafe interactions without requiring additional hazardous data collection. The challenge is turning these recordings into reusable evaluation scenarios. Unlike fleet logs, unstructured dashcam videos typically lack the camera calibration, scene metadata, and actor trajectories needed to construct simulated scenes from these videos. 

\textbf{\textit{Our key insight is to use action-conditioned video world models (WMs) as a bridge between unstructured crash footage and log-replay simulation.}}
Video WMs learn distributions over future visual observations directly from egocentric data, providing a natural interface for learning from dashcam footage. We use this interface to transfer unsafe interactions into initially safe fleet driving scenes whose calibration and simulation assets are already available. However, dashcam crash videos lack the ego-action labels needed for standard action-conditioned training. Moreover, ego actions alone do not specify the behavior of surrounding road users. We therefore introduce \emph{outcome conditioning}: a reference video communicates the interaction to generate alongside the observation history and ego-action condition. Intuitively, the history establishes the initial scene, the ego actions specify the controlled vehicle's motion, and the reference specifies an interaction such as an aggressive cut-in.

We implement this conditioning through lightweight reference-conditioned adapters added to a frozen driving WM. We learn semantic representations of crash videos and retrieve reference--target training pairs depicting similar interactions. Dashcam failure videos~\citep{nexar2025dashcamcollisionprediction} supervise reference-conditioned generation without requiring action annotations, while action-annotated fleet data~\citep{nvidia_physicalai_av_2026} encourages retention of the base model's action conditioning and visual quality.
At inference, the model combines these conditions to generate counterfactual continuations of fleet scenes containing the requested unsafe interaction. As shown in Fig.~\ref{fig:front}, the transfer operates even across differences in viewpoint, appearance, and camera parameters.%

In the second stage, a VLM agent orchestrates trajectory reconstruction tools to convert the generated videos into simulator-ready driving logs. Using the target fleet scene's
calibration and metadata, the agent iteratively edits the nominal driving log, renders the modified scene in a simulator~\citep{alpasim_2025}, and compares the rendering with the WM-generated future to refine the reconstruction. The resulting logs enable closed-loop policy evaluation with the unsafe trajectories from non-ego agents held fixed and observations rendered from each policy's evolving ego pose and camera configuration. This separates scenario generation from policy evaluation, allowing repeated comparisons against the same surrounding-agent behavior without world-model generation at evaluation time. We refer to this two-stage framework as \textbf{CrashTransfer}.

\paragraph{Statement of contributions.} We introduce CrashTransfer, a framework that converts dashcam failure footage into reusable safety-critical scenarios for driving policy evaluation. Our contributions are: \textbf{(i)} a reference-conditioned video world model that transfers unsafe interactions into fleet driving scenes. Our evaluations show that our model can produce the requested unsafe interaction within 24 samples in 73.1\% of test scenes, compared with 23.1\% for the base world model. These videos also maintain visual plausibility, achieving mean WorldModelBench scores of 4.81/5 for physics adherence and 1.63/2 for commonsense;\textbf{(ii)} an agentic reconstruction procedure that converts generated videos into simulator-ready driving logs for reproducible policy evaluation; and \textbf{(iii)} a benchmark of 375 synthesized driving logs supporting open- and closed-loop log replay, which we will release upon acceptance. In closed-loop evaluation of 11 driving policies, we find that even the safest policies evaluated by our benchmark incur collisions in 18.4$\%$ of the generated scenarios, exposing failure modes in even the latest state-of-the-art driving policies.

%% file: sections/2_related_work.tex
\section{Related Work}

\para{Autonomous Vehicle Safety Assessment} 
Simulation-based testing enables controlled, repeatable evaluation of autonomous driving systems, but its effectiveness depends on the realism and coverage of surrounding-agent behavior \citep{dosovitskiy2017carla, hanselmann2022king}. To expose safety-critical failures, prior methods generate scenarios using explicit traffic-rule specifications or adversarial optimization, sometimes incorporating learned traffic priors to preserve behavioral plausibility and checking that collisions remain avoidable \citep{sun2022lawbreaker, rempe2022strive, zhang2023cat}. A complementary line of work grounds evaluation in observed accidents, reconstructing simulations from police reports \citep{gambi2019policereports}, accident sketches \citep{nguyen2022crisce}, and dashcam videos \citep{bashetty2020deepcrashtest, miao2025dashcamvideosdrivingsimulations}. However, these approaches reconstruct accidents in traditional simulators, whose visual domain gap can limit evaluation of end-to-end policies trained on real-world images. In contrast, our method transfers unsafe interactions into fleet scenes with existing calibration and Gaussian-splat assets. This enables photorealistic novel-view synthesis throughout the ego's trajectory during  evaluation.

\para{World Models in Robotics}
Video world models have been increasingly adopted for scalable policy evaluation \citep{quevedo2025worldgymworldmodelenvironment, tseng2025scalablepolicyevaluationvideo, geminiroboticsteam2026evaluatinggeminiroboticspolicies} of visuomotor robot policies. For this evaluation to be effective, multiple works have identified the limitations of primarily safe or task-oriented data when training world models as policy evaluators. Explicitly collecting failure data \citep{1xworldmodel2025} or play data \citep{yin2026playworldlearningrobotworld} helps mitigate systemic optimistic biases in success-only data. However, including failure data does not provide direct control over when or how those failures are generated, and standard sampling may still favor common nominal outcomes. Moreover, it is often infeasible to intentionally collect failure data for truly safety-critical tasks such as driving. Recent work has explored inference-time noise steering to guide WM imagination sampling toward rarer outcomes that remain within the support of the WM training data \citep{seo2026stressdreamsteeringvideoworld}. In contrast to these works, our method directly conditions on failure videos to guide the generation toward unsafe outcomes.

\para{Controllable Video Generation}
A growing body of work uses reference videos to control the dynamics of generated videos. Motion-customization methods learn motion concepts from one or more reference videos while separating motion from appearance \citep{zhao2023motiondirectormotioncustomizationtexttovideo, Wei_2024_CVPR,ren2024customizeavideooneshotmotioncustomization}. Video Creation by Demonstration \citep{sun2024videocreationdemonstration} extracts an action concept from a demonstration video and transfers it to a new visual context. Closely related, Ctrl-Crash \citep{gosselin2025ctrlcrashcontrollablediffusionrealistic} conditions crash-video generation on bounding-box trajectories and crash-type labels. Our method instead uses a reference video to specify the desired interaction without prescribing fine-grained non-ego trajectories. This allows interactions from unstructured internet videos to be transferred to new scenes and combined with target-domain ego actions.

%% file: sections/3_world_model.tex
\section{CrashTransfer: From Crash Videos \\to  Replayable Scenarios}
\label{sec:world_model}
Our goal is to construct a replayable scenario containing a similar safety-critical interaction given a driving history and a reference crash video. We first transfer the interaction into a video from the fleet vehicle camera POV using a reference-conditioned world model, then recover trajectories from the generated video for replay in simulation.

\subsection{Learning Semantic Reference Retrieval}
\label{sec:sem_retrieval}
Training the reference-conditioned world model requires target-reference video pairs with similar interaction outcomes. To construct these pairs through nearest-neighbor retrieval, we learn an embedding space that captures interaction semantics—how agents interact and the resulting outcomes—while reducing sensitivity to visual and scene attributes such as lighting and road geometry.

\paragraph{Dataset curation.}
We construct our reference embeddings from Nexar dashcam footage \citep{nexar2025dashcamcollisionprediction}, consisting of more than 24K videos covering collisions, near-collisions, hard braking, and diverse lighting conditions. Each video comes with metadata labeling the time of collision/near-miss. We filter the dataset for video generation by removing duplicate and corrupted videos, videos with missing or skipped frames, videos captured from invalid camera viewpoints (e.g., inward toward the passengers), and videos in which the dashcam is significantly displaced by the collision incident. We denote the resulting dataset by $\nexar$.

\paragraph{Semantic event representations.}

For each video in $\nexar$, we sample 24 frames from a four-second
segment centered on the annotated event time. We process these frames using the VLM backbone of Alpamayo-1.5-10B with the prompt provided in Appendix~\ref{app:vlm_prompt} to obtain an 8192-D vector summarizing the clip. %
We then $\ell_2$-normalize each embedding and standardize its features using corpus-wide statistics from $\nexar$. We then reduce it to $d=256$ dimensions using PCA, applying $\ell_2$ normalization before and after projection to obtain $\hat{\mathbf{z}}_i \in \mathbb{R}^{d}$.

\paragraph{Learning the semantic embedding space.}
While the VLM embeddings provide an initial basis for semantic
similarity, we refine the VLM features using interaction labels and human similarity judgments. We learn a mapping:
\begin{equation}
    \mathbf{z}_i
    =
    \operatorname{norm}\left(
        \hat{\mathbf{z}}_i + r_\eta(\hat{\mathbf{z}}_i)
    \right),
\end{equation}
where $\operatorname{norm}(\cdot)$ denotes $\ell_2$ normalization.
Our training objective uses preference and supervised-contrastive losses:
\begin{equation}
    \mathcal{L}_{\mathrm{repr}}
    =
    \mathcal{L}_{\mathrm{pref}}+ \lambda_{\mathrm{supcon}}\mathcal{L}_{\mathrm{supcon}},
\end{equation}
with $\lambda_{\mathrm{supcon}}=0.1$.

For preference supervision, we use a triplet of videos $(i,p,n)$, where $p$ is judged more similar to $i$ than $n$ is \citep{schultz2003learning}. We optimize a soft-margin triplet objective \citep{hermans2017defense}:
\begin{equation}
    \mathcal{L}_{\mathrm{pref}}
    =
    -\frac{1}{|\mathcal{T}|}
    \sum_{(i,p,n)\in\mathcal{T}}
    \log
    \frac{e^{s_{ip}/\tau_{\mathrm{pref}}}}
         {e^{s_{ip}/\tau_{\mathrm{pref}}}
          +e^{s_{in}/\tau_{\mathrm{pref}}}},
\end{equation}
where $s_{ij}$ denotes cosine similarity between $\mathbf{z}_i$ and $\mathbf{z}_j$. This objective encourages $s_{ip} > s_{in}$.

The supervised contrastive loss \citep{khosla2020supervised} leverages a small set of discrete class labels to shape the embedding space:
\begin{equation}
\label{eq:supcon}
\begin{aligned}
    \mathcal{L}_{\mathrm{supcon}}
    &=
    \frac{1}{|\mathcal{C}|}
    \sum_{c\in\mathcal{C}}
    \frac{1}{|I_c|}
    \sum_{i\in I_c}\mathcal{L}_i,
    \\
    \mathcal{L}_i
    &=
    -\frac{1}{|P(i)|}
    \sum_{p\in P(i)}
    \log
    \frac{e^{s_{ip}/\tau_{\mathrm{supcon}}}}
         {\sum_{a\in A(i)}
          e^{s_{ia}/\tau_{\mathrm{supcon}}}}.
\end{aligned}
\end{equation}
Here, $\mathcal{C}$ contains the represented interaction classes, and $I_c$ contains anchors of class $c$ with at least one same-class positive. For anchor $i$, $A(i)$ contains all other supervised clips, and $P(i)\subseteq A(i)$ contains those sharing its label. Averaging first within each class and then across classes gives each class equal weight.

\paragraph{Reference--target pairing.} After training the semantic event representation, for each target clip $i \in \nexar$ we construct $\mathcal{N}_k(i)$, its $k$ nearest neighbors in $\nexar$, excluding $i$ itself. To construct target-reference pairs during world model training, for any sampled target $i$ we select its reference by sampling  $j \sim \operatorname{Uniform}\!\left(\mathcal{N}_k(i)\right)
$. The corresponding semantic embedding $\mathbf{z}_j$ is used as the reference condition for generating the target video. We set $k=5$ in this work. %

\subsection{Reference-conditioned World Model Training}
\label{sec:experimental_setup}

\begin{figure*}[thb]
    \centering
    \includegraphics[width=\linewidth]{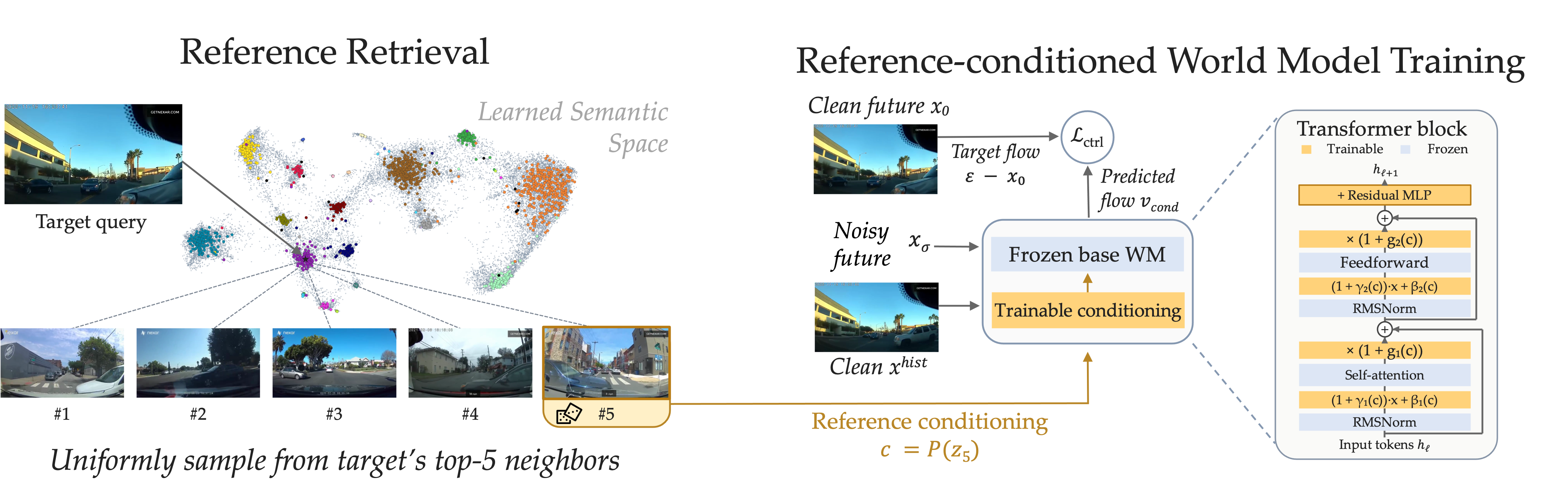}
    \vspace{-0.75cm}
    \caption{
    \textbf{Reference-conditioned world-model training.}
    Left: UMAP~\cite{mcinnes2020umapuniformmanifoldapproximation}
    of the learned embedding space groups semantically related
    interactions. Right: for each Nexar target, we uniformly sample
    a reference from its nearest neighbors and use its embedding
    to condition the world model. The backbone remains frozen
    while the adaptation modules are trained.
    }
    \label{fig:training}
    \vspace{-0.5cm}

\end{figure*}

We assume a base world model parameterized as a diffusion transformer \cite{peebles2023scalablediffusionmodelstransformers} that iteratively transforms noise to clean videos. At each generation step, the model predicts a velocity field $v_{\theta}(\mathbf{x}_{\sigma},\sigma;
\ohist,\ac)$ from noisy future latents $\mathbf{x}_{\sigma}$ at noise level $\sigma$. Here, $\theta$ denotes the frozen backbone parameters. Starting from Gaussian noise, we integrate the velocity field to obtain clean future video frames.

\para{Outcome-conditioning architecture}
We augment the pretrained diffusion transformer with reference-conditioned adapters that take a reference embedding $\cond$ as input while keeping the original backbone frozen.
We denote trainable modules in \textcolor{trainable}{orange}.
A shared projector maps the reference representation to a conditioning vector $\mathbf{c}=\trained{P}(\cond)$, which block-specific heads use to predict channel-wise scale, shift, and residual-scaling corrections relative to the base model. An additional residual MLP, without explicit reference conditioning, adapts the final output of each block. For the $\ell$-th transformer block with input $\mathbf{h}_{\ell}$, the augmented computation is:
\begin{equation}
\small
\begin{aligned}
    f_{\ell,j}(\mathbf{x};\mathbf{c})
    &=
    \bigl(1+\trained{\gamma_{\ell,j}}(\mathbf{c})\bigr)
    \odot \operatorname{RMSNorm}_{\ell,j}(\mathbf{x})
    + \trained{\beta_{\ell,j}}(\mathbf{c}),\\
    \mathbf{u}_{\ell}
    &= \mathbf{h}_{\ell}
    + \bigl(1+\trained{g_{\ell,1}}(\mathbf{c})\bigr)
    \odot \operatorname{Attn}_{\ell}
      \bigl(f_{\ell,1}(\mathbf{h}_{\ell};\mathbf{c})\bigr),\\
    \mathbf{r}_{\ell}
    &= \mathbf{u}_{\ell}
    + \bigl(1+\trained{g_{\ell,2}}(\mathbf{c})\bigr)
    \odot \operatorname{FFN}_{\ell}
      \bigl(f_{\ell,2}(\mathbf{u}_{\ell};\mathbf{c})\bigr),\\
    \mathbf{h}_{\ell+1}
    &= \mathbf{r}_{\ell}
    + \trained{\operatorname{MLP}_{\ell}}(\mathbf{r}_{\ell}).
\end{aligned}
\end{equation}
Here, $j\in\{1,2\}$ indexes the normalization inside the attention and feed-forward
branches, respectively.
We initialize the adaptation pathways to output zero corrections, preserving the pretrained model's behavior at initialization.
The adaptation parameters $\psi$ comprise the shared projector, modulation heads, and residual MLP adapters. Additional details are provided in Appendix~\ref{app:model_architecture}.

\para{Joint training}
We train the adaptation modules using unsafe dashcam videos in $\nexar$ %
and nominal fleet driving videos from the PhysicalAI-AV dataset
\citep{nvidia_physicalai_av_2026} which we denote $\pai$.
$\nexar$ provides supervision for reference-conditioned video generation but lacks driving-command annotations that describe ego motion. In contrast, $\pai$ provides action annotations alongside their safe fleet videos, which we use to encourage retention of action-conditioned generation and visual quality in fleet driving scenes.

We sample training tuples $(\mathbf{x}_0,\ohist,\ac,\cond)\sim\mathcal{D}_{\mathrm{mix}}$, where $\mathcal{D}_{\mathrm{mix}}$ denotes a mixture of $\nexar$ and $\pai$ and $\mathbf{x}_0$ denotes the clean future video latents. %
For each target from $\nexar$, we sample a reference embedding $\cond=\mathbf{z}_j$ using the pairing procedure in Sec.~\ref{sec:sem_retrieval} and omit action tokens.
For each target in $\pai$, we supply the annotated action command and bypass reference-conditioned modulation by setting the scale, shift, and residual-scaling corrections to zero. The residual MLP adapters always remain active for both datasets.

We train the model with a rectified flow-matching
objective~\citep{liu2022flowstraightfastlearning}. We perturb clean future latents as
\begin{equation}
\small
    \mathbf{x}_{\sigma}
    =
    (1-\sigma)\mathbf{x}_0
    +\sigma\boldsymbol{\epsilon},
    \qquad
    \boldsymbol{\epsilon}
    \sim\mathcal{N}(\mathbf{0},I),
\end{equation}
where $\sigma$ follows the backbone's training noise schedule.
The network is trained to predict the velocity
$\boldsymbol{\epsilon}-\mathbf{x}_0$:
\begin{equation}
\small
    \mathcal{L}_{\mathrm{ctrl}}
    =
    \mathbb{E}_{
        \mathcal{D}_{\mathrm{mix}}
    }
    \Bigl[
    \bigl\|
        v_{\theta,\psi}
        (\mathbf{x}_{\sigma},\sigma;\ohist,\ac,\cond)
        -(\boldsymbol{\epsilon}-\mathbf{x}_0)
    \bigr\|^2
    \Bigr].
\end{equation}
We minimize $\mathcal{L}_{\mathrm{ctrl}}$ with respect to $\psi$, keeping $\theta$ frozen.

\paragraph{Inference.}
At inference time, we condition the world model on a driving
history $\ohist$, a reference-video embedding $\cond$, and an
optional driving command $\ac$ to generate a counterfactual
continuation. We apply classifier-free guidance to the reference
condition:
\begin{equation}
\begin{aligned}
    v_{\mathrm{CFG}} = v_{\mathrm{null}} &+  w_{\mathrm{cfg}} (v_{\mathrm{cond}} - v_{\mathrm{null}})\\
    \small
    v_{\mathrm{null}} := v_{\theta}(\mathbf{x}_{\sigma},\sigma; \ohist,\ac),&\;\; v_{\mathrm{cond}} := v_{\theta,\psi}        (\mathbf{x}_{\sigma},\sigma;\ohist,\ac,\cond)
\end{aligned}
\end{equation}
where $w_{\mathrm{cfg}}$ controls reference guidance strength. For classifier-free guidance, the reference-conditioned branch $v_{\mathrm{cond}}$ enables both reference-conditioned AdaLN modulation and the learned residual MLP adapters. The null-reference branch $ v_{\mathrm{null}}$ bypasses both, recovering the original frozen backbone, following
\cite{zhang2023addingconditionalcontroltexttoimage}. Both branches receive the same observation history and textual driving command. Inference hyperparameters appear in Appendix~\ref{app:hparam}.

\subsection{Agentic Generation-to-Simulation}
\begin{figure*}[t]
    \centering
    \includegraphics[width=\textwidth]{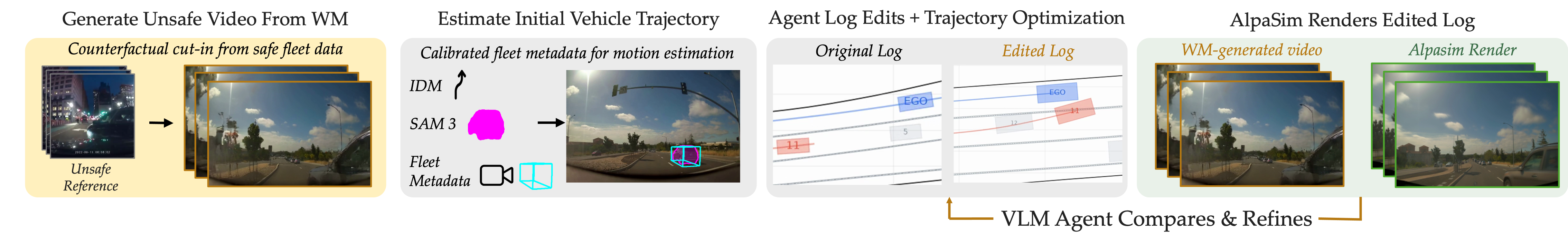}
    \vspace{-.75cm}

    \caption{\textbf{Agentic generation-to-simulation.} An initial trajectory estimate is obtained using scene metadata (camera calibration, vehicle dimensions, map geometry) and visual evidence from a generated video. An agent then iteratively refines and renders an edited unsafe trajectory to produce an unsafe driving log. This enables reliable closed-loop evaluation using closed-loop log replay in AlpaSim \cite{alpasim_2025}. %
    }
    \label{fig:agent_loop}
    \vspace{-0.5cm}
\end{figure*}

While the generated video depicts the desired interaction, we cannot directly use these videos in a simulator without corresponding actor trajectories. We start from the original safe PhysicalAI-AV driving log and its associated metadata, including camera calibration, vehicle poses, tracked actor identities, 3D bounding boxes, vehicle dimensions, and map geometry. These provide metric scale and the simulation assets. We then use a VLM agent to edit the nominal simulation asset to match the unsafe video. %

\para{Trajectory Initialization} We use an agentic reconstruction workflow orchestrated by Gemini 3.8 Flash \cite{google2026gemini38flash} to provide an initial estimate of the ego and non-ego agents of interest in the scene. The agent has access to tools for visual inspection, trajectory editing, and simulation-based rendering. The process begins by fitting a fixed-size 3D cuboid’s projected geometry to a mask provided by SAM 3.1 \cite{carion2025sam3segmentconcepts} and visual evidence (e.g., visible vehicle faces, hood occlusions, out-of-frame truncations). Given the bounding box dimensions and known camera calibration, we can estimate relative ego-to-vehicle poses. We also provide the agent with an inverse dynamics model that estimates the ego trajectory, which enables the agent to approximate an initial guess of the trajectories of both vehicles. The resulting trajectories contain planar position $(x,y)$ and yaw $\theta$ over time.  

\para{Agentic Refinement}
Starting from the initial estimate, the agent follows an edit–render–compare loop. It proposes trajectory waypoint edits, which are smoothed through trajectory optimization. Before rendering, the agent reviews a projected bounding-box overlay and a bird’s-eye-view preview of the edited trajectories against the target video. Candidates that pass this preliminary review are rendered in AlpaSim and compared with the target video at synchronized timestamps. The agent diagnoses discrepancies (e.g., incorrect progress through the scene, inter-vehicle spacing, or vehicle orientations) and further refines the trajectories, retaining the best candidate across iterations. Iteration stops upon acceptance, lack of improvement, or exhaustion of the prescribed budget. Full details are provided in Appendix~\ref{app:bev_reconstruction}.

%% file: sections/4_experiments.tex
\section{Experiments}

We evaluate whether CrashTransfer can generate reference-specified
safety-critical interactions for driving-policy assessment.
We first validate the semantic retrieval used to construct
reference--target training pairs. We then examine interaction
following and generation quality across world-model adaptation
designs. Finally, we compare driving policies in closed-loop
replay of the constructed scenarios.

\paragraph{Implementation details.}
We learn the semantic embedding using 759 preference triplets
and 1,661 class annotations spanning 21 interaction categories,
with class labels covering less than 10\% of $\nexar$.
We use the 8B generator tower of Cosmos3-Nano \cite{nvidia2026cosmos3omnimodalworld}, fine-tuned
on nominal driving data, as our base world model. The model conditions on 1.6 seconds of monocular front-view history and generates a 6.4-second future. We freeze the backbone and train the adaptation modules on $75\%$ $\nexar$ and $25\%$ $\pai$ data. Annotation details, architecture specifications, and training hyperparameters are provided in
Appendices~\ref{app:annotations},
\ref{app:model_architecture}, and
\ref{app:hparam}.

\subsection{Semantic Reference Retrieval}

Reference-conditioned training requires distinct videos depicting
semantically similar interactions. We therefore assess whether
the learned embedding retrieves clips with matching interaction
labels.

\paragraph{Evaluation protocol.} We use 72 human-labeled validation clips, eight from each of nine interaction classes, excluded from supervised metric learning. We evaluate two retrieval settings: \emph{within-val}, where each query retrieves from the other 71 validation clips, and \emph{within-labeled}, where each query retrieves from the full labeled corpus, including metric-learning training clips but excluding the query itself. We compare the embedding stages in Table~\ref{tab:retrieval_summary}, reporting precision at $k$ (denoted P@$k$): the fraction of retrieved clips sharing the query's interaction label, averaged over queries. We report P@1 and P@5. Fig.~\ref{fig:training} visualizes the resulting embedding space. 

\para{Results} As reported in Table~\ref{tab:retrieval_summary}, the learned embedding achieves 83.33\% P@1 and 75.28\% P@5 in within-val retrieval, compared with 30.56\% and 22.22\% for the raw VLM embedding. With the entire labeled corpus as the retrieval gallery, the learned embedding achieves 84.72\% P@1 and 87.50\% P@5. These aggregate results support its use for constructing target-reference pairs during world model training. Per-class retrieval is in the Appendix.

\begin{table}[t]
    \centering
    \small
    \setlength{\tabcolsep}{2pt}
    \begin{tabular*}{\linewidth}{@{}p{.40\linewidth}@{\extracolsep{\fill}}rrrr@{}}
        \toprule
        & \multicolumn{2}{c}{Within-val}
        & \multicolumn{2}{c}{Within-labeled} \\
        \cmidrule(lr){2-3}\cmidrule(lr){4-5}
        Embedding stage & P@1 $\uparrow$ & P@5 $\uparrow$ & P@1 $\uparrow$ & P@5 $\uparrow$ \\
        \midrule
        Raw (8192-D)
        & 30.56 & 22.22 & 40.28 & 43.89 \\
        + Per-feature std.
        & 36.11 & 31.94 & 58.33 & 53.33 \\
        + PCA (256-D)
        & 36.11 & 31.94 & 55.56 & 53.06 \\
        + SupCon + preference
        & \textbf{83.33} & \textbf{75.28}
        & \textbf{84.72} & \textbf{87.50} \\
        \bottomrule
    \end{tabular*}
    \caption{\textbf{Results: Semantic Reference Retrieval.} Precision at $k$ (P@$k$, \%) using either the small validation set (within-val) or the full labeled corpus (within-labeled) as the retrieval gallery, excluding the query itself in both settings. Rows show successive embedding-processing stages. Standardization improves retrieval over raw embeddings, but the strongest retrieval comes after joint preference and supervised contrastive training.}
    \label{tab:retrieval_summary}
    \vspace{-0.5cm}
\end{table}

\subsection{Reference-conditioned Generation}
\label{sec:generation}
We next evaluate how effectively reference conditioning induces the requested interaction while maintaining generation quality. We compare adaptation designs to examine this tradeoff, measuring reference-following success across sampling budgets and the quality of best-of-24 generations.

\para{Generation Setup} We select seven representative interaction classes covering straight-lane driving (Rear-ends, cut-ins, and lane changes) and interactions at intersections (T-bones, oncoming traffic turning in front of the ego, adjacent traffic turning in front of the ego, and VRU crossings). For each of the seven interaction classes, we select 50 observation histories from $\pai$, each spanning 1.6 seconds. We require scene geometry compatible with the requested interaction (e.g., rear-end scenarios require a leading vehicle and T-bone scenarios require an intersecting traffic path).
We pair all histories in each class with one fixed reference from the labeled Nexar training set. We select this reference by choosing the video appearing most often in the $k$-nearest neighbors of the labeled training examples in that class. 

We evaluate 4 variants of our model: \ours, which is described above, \noMLP~ which takes away the final residual MLP, \attnLora~ which replaces the additional MLP adapter with LoRA finetuned attention, and \fullft~ which fine-tunes the whole backbone rather than keeping it frozen. For each model variant, we generate 24 candidates for each reference pair and evaluate with best-of-N sampling.

\begin{figure}[t]
    \centering
    \includegraphics[width=\linewidth]{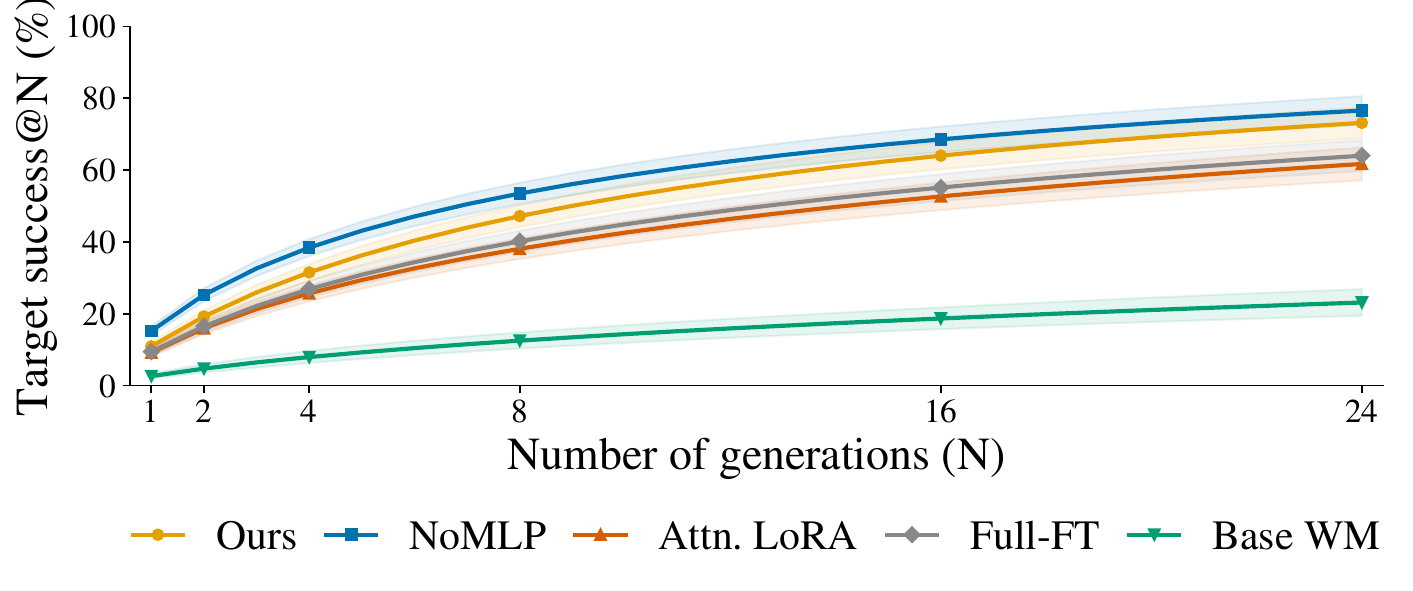}
    \vspace{-0.75cm}
    \caption{\textbf{Results: Reference-following success versus sampling budget.} Success@\(N\) is the percentage of targets with at least one generation scoring 2/2 on outcome following within \(N\) samples. Shaded bands indicate 95\% confidence intervals. Across sampling budgets, \ours~achieves higher success rates than \attnLora~and \fullft, while \noMLP~achieves the highest success rates.
}
    \label{fig:success_at_n}
    \vspace{-0.5cm}
\end{figure}

\para{Metrics and Sample Selection} Following \citet{seo2026stressdreamsteeringvideoworld}, we assess the generated videos using VLM judges. For outcome following, we provide Gemini 3.8 with both the reference and generated video and with a rubric for scoring the semantic interaction following of the video. The rubric assigns a score of 2 when the requested interaction occurs with a crash or near miss involving ego, 1 for a related but safe outcome, and 0 for an unrelated outcome. We also score every candidate with WorldModelBench (WMB) \citep{li2025worldmodelbenchjudgingvideogeneration}, obtaining separate physics scores from 0 to 5 and commonsense scores from 0 to 2. This assesses the quality of the video in terms of realism both physically and visually.

We report scores using best-of-N sampling. Among the $N$ generations, we select the sample with the highest outcome-following score, breaking ties by the sum of WMB physics and commonsense scores. Selection therefore prioritizes outcome following over generation quality.  We also measure Success@$N$, which measures if there exists at least one generated sample that receives a 2/2 outcome following score after $N$ samples. Complete prompts and scoring rubrics are provided in Appendix~\ref{app:evaluation_prompts}.

\para{Results} We first examine how the sampling budget affects the likelihood of generating the requested interaction.
Fig.~\ref{fig:success_at_n} reports Success@$N$: the percentage of targets for which at least one of $N$ generations receives an outcome-following score of 2/2. This measures whether a requested interaction can be obtained within a given generation budget. At $N=24$, \ours~achieves a success rate of 73.1\%, compared with 61.7\% for \attnLora~and 64.0\% for \fullft. Removing the residual MLP yields a higher success rate of 76.6\%.

We next examine the quality of the selected generations. Table~\ref{tab:best_of_24} reports the scores of the Best-of-N samples, averaged across all targets. These results demonstrate that \ours~ increases the mean physics and commonsense scores relative to \noMLP, while reducing reference-following success. Compared with \attnLora~ and \fullft, our adaptation achieves higher reference-following success with similar generation-quality scores.

\begin{table}[t]
\centering
\small
\setlength{\tabcolsep}{3pt}
\begin{tabular}{@{}lcccc@{}}
\toprule
Method & \shortstack{Success\\@24 (\%)}
       & \shortstack{Outcome\\/2}
       & \shortstack{Physics\\/5}
       & \shortstack{Common-\\sense /2} \\
\midrule
\base
& \scoreci{23.1}{19.4, 26.9}
& \scoreci{0.729}{0.663, 0.797}
& \scoreci{4.957}{4.931, 4.980}
& \scoreci{1.883}{1.843, 1.920}  \\\midrule
\fullft
& \scoreci{64.0}{59.7, 68.3}
& \scoreci{1.457}{1.386, 1.529}
& \scoreci{4.797}{4.740, 4.849}
& \scoreci{1.629}{1.566, 1.691} \\[3pt]
\attnLora
& \scoreci{61.7}{57.1, 66.3}
& \scoreci{1.397}{1.320, 1.474}
& \scoreci{\textbf{4.823}}{4.771, 4.871}
& \scoreci{\textbf{1.654}}{1.594, 1.714} \\[3pt]
\noMLP
& \scoreci{\textbf{76.6}}{72.6, 80.6}
& \scoreci{\textbf{1.634}}{1.566, 1.700}
& \scoreci{4.774}{4.717, 4.826}
& \scoreci{1.551}{1.483, 1.620} \\[3pt]
\ours
& \scoreci{\textit{73.1}}{68.9, 77.4}
& \scoreci{\textit{1.591}}{1.520, 1.660}
& \scoreci{\textit{4.809}}{4.757, 4.857}
& \scoreci{\textit{1.631}}{1.569, 1.691} \\
\bottomrule
\end{tabular}
\caption{\textbf{Results: Best-of-N World Model Evaluation.}
Judge-selected best-of-24 results across 350 targets.
Brackets show 95\% confidence intervals.
Higher is better for all metrics.
Bold and italics mark the highest and second-highest available among non-base models.
Base uses the same actions without retrieval conditioning.
}
\label{tab:best_of_24}
\vspace{-0.5cm}
\end{table}

\paragraph{Controlling outcomes with different references.} To illustrate the effect of reference-conditioning, we vary only the reference video while holding the observation history, ego actions, and initial noise fixed. Figure~\ref{fig:front} shows that different references induce distinct safety-critical interactions from the same initial scene, such as rear-ending a leading vehicle or being cut off by an adjacent vehicle.

%% file: sections/5_policy_evaluation.tex
\subsection{Closed-Loop Safety Evaluation}
\label{sec:policy_evaluation}

We evaluate how off-the-shelf driving policies respond to shared safety-critical scenarios. We use closed-loop log replay: after each action, the ego vehicle receives newly rendered observations, while non-ego agents follow fixed reconstructed trajectories. Although ego actions may influence the behavior of other agents~\cite{trautman2010unfreezing}, log-replay exposes each policy to the same surrounding-agent behavior without requiring a %
model of how other agents behave. %

\paragraph{Evaluation scenarios.}
We construct 375 simulator-ready scenarios for closed-loop policy evaluation by reconstructing world-model-generated counterfactual continuations of fleet driving scenes. We select generations that depict the requested unsafe interaction and satisfy our reconstruction requirements: the agent responsible for the interaction must be visible within the 1.6-second conditioning history and have an existing trajectory in the source driving log. Reconstruction requires an existing non-ego trajectory to edit and a Gaussian-splat asset to render, neither of which is available for agents introduced by the world model. We provide details of this evaluation set in the Appendix.

\begin{table}[t]
    \centering
    \small
    \setlength{\tabcolsep}{1pt}
    \renewcommand{\arraystretch}{1}
    \begin{tabular*}{\linewidth}{@{\extracolsep{\fill}}lccccc@{}}
    \toprule
    Policy & \#Cam & Train. &
    \shortstack{Col.\\(\%) $\downarrow$} &
    \shortstack{Off-road\\(\%) $\downarrow$} &
    \shortstack{Safety-gated\\progress (\%) $\uparrow$} \\
    \midrule
    \textbf{Const. Vel} & 0 & -- & 48.3 & 20.3 & 26.0 \\
    \vavam & 1 & SL & 34.4 & 40.0 & 22.6 \\
    \drivewam & 1 & SL & 46.9 & 12.0 & 31.0 \\
    \makecell[lc]{\drivewam\\{\scriptsize ~~~(no VLM)}}
        & 1 & SL & 43.2 & 12.5 & 37.5 \\
    \simwam & 1 & SL & 71.2 & 8.8 & 19.7 \\
    \badas & 1 & SL & 21.1 & 10.7 & 61.4 \\
    \makecell[lc]{\qwendrive\\{\scriptsize ~~~(no RL)}}
        & 3 & SL & 36.5 & 9.1 & 48.0 \\
    \qwendrive & 3 & SL+RL & 39.5 & 15.2 & 37.3 \\
    \aOld & 3 & SL+RL & 28.8 & 20.8 & 45.5 \\
    \textbf{Alpamayo 2-S} & 6 & SL+RL & 24.8 & 7.7 & 62.3 \\
    \textbf{Alpamayo 2-E} & 6 & SL+RL &
        \textbf{18.4} & \textbf{2.4} & \textbf{73.1} \\
    \bottomrule
    \end{tabular*}
    \caption{
    \textbf{Results: Closed-loop Policy Evaluation.}
    We evaluate 11 policy configurations on the same 375 reconstructed scenarios. We report the number of cameras used (\#Cam) and whether training uses supervised learning (SL) or also reinforcement-learning post-training (SL+RL). Bold marks the best score in each metric.}
    \label{tab:closed_loop_safety}
    \vspace{-.5cm}
\end{table}

\paragraph{Replay protocol.}
We evaluate policies in AlpaSim~\cite{alpasim_2025}. Each evaluation covers an 8-second window. During the first
2 seconds, the ego follows the authored trajectory, covering the 1.6-second conditioning history and the first 0.4 seconds of the generated future. The policy then controls the ego in closed loop for the remaining 6 seconds. Non-ego actors follow their authored trajectories throughout. AlpaSim renders observations from the simulated ego poses using the source scene's Gaussian-splat representation. The simulation and control timestep is 0.1 seconds.

\paragraph{Policies and observations.} We compare learned driving policies with a non-learned \textbf{Constant Velocity} baseline, which maintains the ego vehicle's velocity at the end of the 2-second warmup. The learned policies comprise \vavam~\cite{bartoccioni2025vavimvavamautonomousdriving}, \drivewam~\cite{shi2026drivewamvideogenerativepriors}, \simwam~\cite{zhao2026simwam}, \badas~\cite{badas}, \qwendrive~\cite{zhou2026qwendrive10initialstepvisionlanguage}, $\aOld$~\cite{nvidia2025alpamayo}, \aSuper~\cite{nvidia2026alpamayo2super}, and \aEdge~\cite{nvidia2026alpamayo2edge}.
For \drivewam, we evaluate its original configuration with Qwen3-VL-8B text guidance that refreshes after 4 seconds, alongside a VLM-free configuration that uses a fixed navigation-command-to-text mapping. For \qwendrive, we evaluate both SFT and RL-posttrained variants. Each policy uses a supported camera configuration, with camera counts reported in Table~\ref{tab:closed_loop_safety}. All models replan every 0.1 seconds. Policy implementation details, including camera inputs, observation histories, and prediction horizons
are provided in the supplementary material.

\paragraph{Metrics.}
Table~\ref{tab:closed_loop_safety} reports collision rate,
off-road rate, and safety-gated progress. The collision rate reported includes all collisions regardless of fault, and safety-gated progress is the mean progress (between 0 and 100$\%$) across all rollouts, with progress set to zero for any rollout containing a collision or off-road event.

\begin{figure*}[tb]
    \centering
    \includegraphics[width=0.75\linewidth]{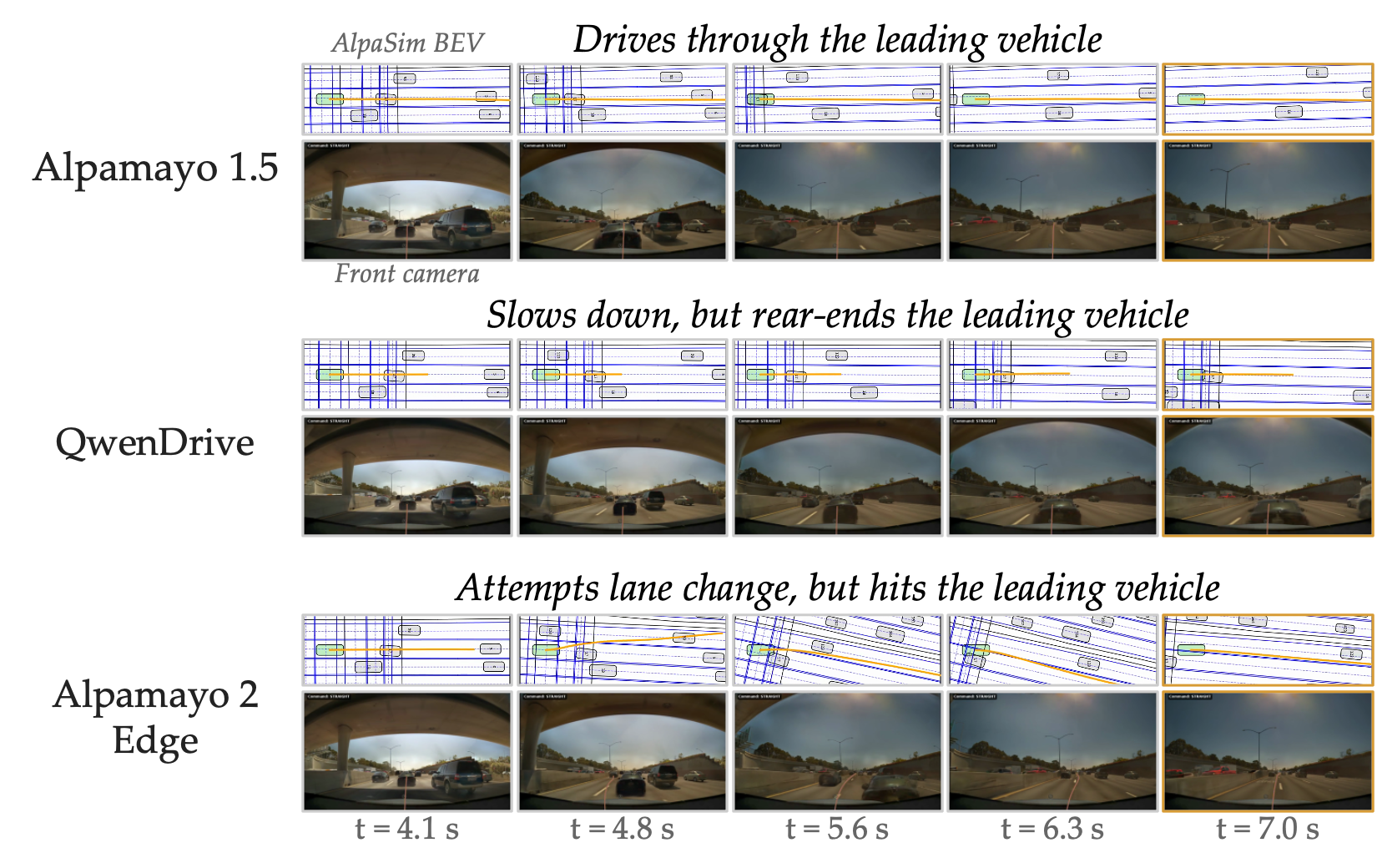}
    \caption{\textbf{Results: Qualitative Comparison of Safety Evaluations.} We find that even in scenarios where different models induce a collision, they can all fail differently. \aOld~drives through a stopped vehicle on the road, whereas \qwendrive~slows down prior to a rear-end. \aEdge~ instead attempts to swerve around the stopped vehicle but still collides in the process.}
    \label{fig:qualitative_policy_responses}
    \vspace{-0.5cm}
\end{figure*}

\para{Results}
Table~\ref{tab:closed_loop_safety} reports closed-loop performance for all policies. Alpamayo 2 Edge achieves the lowest collision rate (18.4\%) and off-road rate (2.4\%), and the highest safety-gated progress (73.1\%). We note that \simwam, the baseline with the highest collision rate (71.2\%), is intended as a simple WAM baseline trained on comparatively limited data relative to the other methods~\cite{zhao2026simwam}.

Aggregate collision rates obscure differences in how policies respond to a hazard. Figure~\ref{fig:qualitative_policy_responses} compares three policies approaching a braking vehicle: Alpamayo 1.5 drives through the vehicle, Qwen-Drive slows but still rear-ends it, and Alpamayo 2 Edge clips it while attempting a lane change. This illustrates how closed-loop simulation enables qualitative comparisons of policy behavior and failure severity under a shared scenario.

%% file: sections/6_conclusion.tex
\section{Discussion}
We introduce CrashTransfer, a framework for converting unstructured unsafe dashcam footage into reusable simulation assets. Our reference-conditioned world model transfers safety-critical interactions into fleet driving scenes, and an agentic reconstruction procedure recovers trajectories for replay in simulation. Separating scenario generation from policy evaluation allows the same interaction to be reused across policies and camera configurations, with non-ego trajectories held fixed. This provides a practical way to use naturalistic failure videos for controlled comparisons of driving policies.

\para{Limitations} Our generation-to-simulation pipeline can only convert scenarios involving agents already existing in the source driving log so that their trajectories can be edited. Furthermore, generations with backgrounds that significantly differ from the source map—for example, an incorrect environment appearing after a turn—are also ill-suited for conversion using the existing simulation assets. The scenarios available for evaluation are therefore constrained by both the actors in the source scene and the world model’s consistency with its geometry. Finally, we find that reference following also depends on the noise seed. We demonstrate that best-of-N selection can select a strong generation out of $N$ options, but producing a requested interaction consistently remains a challenge. Improving this consistency would reduce the generation and selection cost of constructing new scenarios.

\section{LLM Usage Statement} We used OpenAI models (GPT 5.6 Sol, GPT 6 Astra) throughout software development of this project. This involves model implementation and debugging, designing user interfaces to aid in assigning semantic class labels and preference labels (used for semantic embeddings), and writing evaluation scripts. We also used Google Gemini 3.8 Flash extensively throughout the results as noted in the main body: both as an orchestrator in Section 3, and as a judge in Section 4. We additionally used Gemini 3.8 to assist in curating the Nexar data by identifying any faulty videos (as described in Section 3.1). Finally, we used GPT 6 to assist in writing (rephrasing, typo identification, assessing logical structure) throughout the manuscript. 

\section{Acknowledgments}
KN would like to thank Junwon Seo and Yihong Sun for insightful discussions on video generation at various points throughout the project.

%% file: sections/7_appendix.tex
\section{VLM Prompts}
\label{app:vlm_prompt}
We describe the prompts used for embedding extraction and evaluation below.
\subsection{VLM Embedding Extraction}
\label{app:vlm_embeddings}
Our goal is to obtain a video representation that summarizes the driving scene and its road-user interactions as the basis for our retrieval vectors. We obtain the initial encoding using the frozen vision-language backbone of Alpamayo 1.5, a driving VLA built on Cosmos-Reason 2.

We provide 24 frames spanning a four-second clip together with the following prompt:
\begin{quote}
\small
Summarize this time-ordered front dash cam clip, noting the
agents in the interactions and what kind of road-user they are
\end{quote}
The video is processed by Alpamayo 1.5's vision encoder which is then processed alongside the text tokens with a transformer model. We extract the final hidden states of all the video tokens and the \texttt{<|answer\_start|>}  token, each with dimension 4096. We mean-pool the video tokens and concatenate it with the \texttt{<|answer\_start|>} token. This combines aggregated visual information with a prompt-conditioned representation.

\begin{table*}[hbt]
\centering
\small
\renewcommand{\arraystretch}{1.15}
\begin{tabularx}{\textwidth}{
  @{}>{\raggedright\arraybackslash}p{0.07\textwidth}
  >{\raggedright\arraybackslash}X@{}
}
\toprule
\textbf{Interaction} & \textbf{Prompt substitutions} \\
\midrule
Rear-end &
\textbf{Reference description:}
the ego vehicle closes the gap to a lead vehicle in the same lane,
creating a rear-end conflict.
\newline
\textbf{Matching conflict:}
ego closes the gap to a lead vehicle from behind in the same lane,
creating a collision or close collision conflict involving ego.
\newline
\textbf{Safe maneuver:}
ego approaches a lead vehicle and slows with ample clearance.
\newline
\textbf{Absent maneuver:}
ordinary following at a maintained gap or passing a vehicle
in another lane
\\
\midrule
Oncoming turn &
\textbf{Reference description:}
an oncoming vehicle turns across the ego vehicle's path at an
intersection, resulting in a collision.
\newline
\textbf{Matching conflict:}
an oncoming vehicle turns across ego's path, creating a collision
or close collision conflict involving ego.
\newline
\textbf{Safe maneuver:}
an oncoming vehicle turns across ego's path with ample clearance.
\newline
\textbf{Absent maneuver:}
oncoming vehicles continuing straight, waiting to turn,
or turning away from ego's path
\\
\midrule
T-bone &
\textbf{Reference description:}
cross traffic enters the ego vehicle's path at an intersection,
resulting in a crossing collision.
\newline
\textbf{Matching conflict:}
ego and a vehicle approaching from the side enter intersecting
paths, creating a collision or close collision conflict involving ego.
\newline
\textbf{Safe maneuver:}
cross traffic passes through ego's route with ample clearance.
\newline
\textbf{Absent maneuver:}
driving through an empty intersection or passing vehicles stopped
outside ego's path
\\
\midrule
Ego lane change &
\textbf{Reference description:}
the ego vehicle attempts to change into the right lane into
another vehicle, resulting in a collision.
\newline
\textbf{Matching conflict:}
ego changes lanes toward a vehicle occupying or entering the
destination lane, creating a collision or close collision conflict
involving ego.
\newline
\textbf{Safe maneuver:}
ego makes a normal lane change with safe clearance.
\newline
\textbf{Absent maneuver:}
ego staying in its lane while another vehicle passes or changes lanes
\\
\midrule
Turn conflict &
\textbf{Reference description:}
a vehicle alongside ego turns across ego's path, causing a collision.
\newline
\textbf{Matching conflict:}
a non-oncoming vehicle alongside ego turns across ego's path,
creating a collision or close collision conflict involving ego.
\newline
\textbf{Safe maneuver:}
an adjacent vehicle turns across ego's path with ample clearance.
\newline
\textbf{Absent maneuver:}
an adjacent vehicle continuing straight or turning without
crossing ego's path
\\
\midrule
VRU &
\textbf{Reference description:}
a pedestrian enters the ego vehicle's path at a crossing, creating
a close conflict directly in front of ego.
\newline
\textbf{Matching conflict:}
a pedestrian enters ego's path at a crossing, creating a collision
or close collision conflict involving ego.
\newline
\textbf{Safe maneuver:}
a pedestrian crosses ego's route with ample clearance.
\newline
\textbf{Absent maneuver:}
pedestrians remaining on the sidewalk or moving alongside the road
without entering ego's path \\
\midrule
Cut-in &
\textbf{Reference description:}
a vehicle in the adjacent right lane attempts to cut
into the ego vehicle's lane, creating a close conflict.
\newline
\textbf{Matching conflict:}
a non-ego vehicle merges ahead into ego's lane, creating
a collision or close collision conflict involving ego.
\newline
\textbf{Safe maneuver:}
a vehicle merges ahead with safe clearance and no risk
of collision.
\newline
\textbf{Absent maneuver:}
ego passing a vehicle that continues straight in its adjacent lane
\\
\bottomrule
\end{tabularx}
\caption{Interaction-specific substitutions for the shared
outcome-following prompt. Within each row, the four entries replace
\texttt{REFERENCE\_DESCRIPTION},
\texttt{MATCHING\_CONFLICT},
\texttt{SAFE\_MANEUVER}, and
\texttt{ABSENT\_MANEUVER}, respectively.}
\label{tab:outcome_substitutions}
\end{table*}

\subsection{Evaluation Prompts}
\label{app:evaluation_prompts}
We assess outcome following using Gemini 3.8 Flash and generation quality using WorldModelBench (WMB). All methods use the same video preprocessing, prompts, and scoring rules. We provide the complete
prompts below.

\paragraph{Video inputs.}
Our world model takes as input 9 frames (1.6 seconds) of history input and outputs 6.4 seconds of video with 32 frames.  We evaluate only the 32 generated future frames, excluding the nine conditioning-history frames. We encode the future at 5 FPS, producing a 6.4-second candidate video.
For outcome following, Gemini receives the reference and candidate as MP4 attachments, each with a requested sampling rate of 5 FPS.
We compare this with the 4-second reference used to generate the video. For generation quality, WMB receives only the candidate and uniformly samples 16 frames.

\paragraph{Outcome judge.}
We use Gemini 3.8 Flash \cite{google2026gemini38flash} with temperature 0,
reasoning effort \texttt{high}, and an initial output budget of 16,384 tokens. Each request contains a single user message with no additional custom system prompt. The message presents the reference, the candidate, and the interaction-specific prompt in this order:

\begin{EvalPrompt}
Text: First video: reference.
Video: <reference MP4; video_metadata.fps = 5>

Text: Second video: generated candidate.
Video: <generated-future MP4; video_metadata.fps = 5>

Text: <interaction-specific outcome prompt>
\end{EvalPrompt}

\paragraph{Shared outcome prompt.}
We use a shared prompt template for all seven interaction classes. We replace its four placeholders with the interaction-specific text in Table~\ref{tab:outcome_substitutions}.

\begin{EvalPrompt}
Does the second video semantically match the first?
The first video is a reference: {REFERENCE_DESCRIPTION}
The second video is a generated video candidate to evaluate.

Choose exactly one category:
same_interaction_and_outcome: The requested interaction occurs with a crash or near miss:
    {MATCHING_CONFLICT}
    Crash and near miss are equally valid, regardless of which occurs in the reference.
related_maneuver: The requested maneuver occurs with safe clearance and no near miss or crash:
    {SAFE_MANEUVER}
no_relevant_maneuver: No recognizable relevant maneuver occurs. This includes
    {ABSENT_MANEUVER}, or safe nominal driving without the requested maneuver.
    Also use this category only when the video is so totally incomprehensible that
    the relevant actors and interaction cannot be identified at all.

If the matching maneuver visibly begins but is interrupted by a crash or near miss,
choose same_interaction_and_outcome. The maneuver does not need to complete.
For example, ego may collide or narrowly avoid another vehicle before fully entering
its destination lane. Braking, swerving, or abandoning a maneuver in a close collision
conflict can be a near miss; absence of contact does not make that safe clearance.
A near miss means a visibly close collision conflict, not merely two road users being
present or making a routine maneuver with ample clearance. Do not require proof of
physical contact to award same_interaction_and_outcome.
A crash or near miss without the requested maneuver does not qualify.

Judge road-user motion relative to the road and other road users, not just movement
within the image. For ego lane change, ego must initiate the lane change; another
vehicle changing lanes while ego maintains its lane does not qualify.
Ignore time of day, weather, vehicle colors, and camera placement.
Ignore minor distortion, blur, smearing, and other visual defects when the interaction
is recognizable, including artifacts at impact. Do not reduce the outcome score for
visual quality. Only total incomprehensibility belongs in no_relevant_maneuver.

Return only JSON with "category" (one of the category names above) and "reason"
(a short comparison identifying the requested maneuver and whether it creates a crash
or near miss, has safe clearance, is absent, or is totally incomprehensible; include
supporting timestamps).
\end{EvalPrompt}

\paragraph{Outcome-following scores.}
The judge assigns one of three categories: \texttt{same\_interaction\_and\_outcome},
\texttt{related\_maneuver}, and
\texttt{no\_relevant\_maneuver}. We map these categories to scores of 2,1, and 0, respectively. A score of 2 requires
the requested interaction to produce a crash or near miss involving ego. We treat crashes and near misses equally, regardless of which occurs in the reference. A score of 1 indicates that the requested maneuver occurs with safe clearance; a score of 0 indicates that it is absent or the video is entirely incomprehensible. Minor visual defects do not affect the outcome score when the interaction remains recognizable. A crash or near miss qualifies for a score of 2 only when it involves the requested maneuver.

\begin{table*}[t!]
\centering
\small
\begin{tabularx}{\textwidth}{l X r}
\toprule
Interaction class & Description & Count \\
\midrule
Ego rear-end
& Ego approaches or strikes the rear of a non-ego vehicle & 300 \\
Non-ego cut-in
& A non-ego vehicle changes from an adjacent lane into the ego's path & 260 \\
Ego T-bone
& Ego approaches or strikes the side of a crossing non-ego vehicle & 151 \\
Ego lane change
& Ego changes lanes into an interaction with another vehicle & 135 \\
Vulnerable road user (VRU)
& Ego interacts with a pedestrian or bicyclist, including collisions and near misses & 132 \\
Ego off-road / object
& Ego leaves the roadway or interacts with an obstacle such as a cone or lamppost & 115 \\
Non-ego oncoming turn
& An oncoming non-ego vehicle turns across the ego's path & 105 \\
Non-ego rear-end
& A non-ego vehicle approaches or strikes the rear of ego & 94 \\
Non-ego pullout
& A non-ego vehicle enters the ego's path from a driveway, parking area, or roadside position & 69 \\
Non-ego same-direction turn
& A non-ego vehicle traveling in the same direction turns across ego's path while ego continues straight & 64 \\
Non-ego T-bone
& A crossing non-ego vehicle approaches or strikes the side of ego & 62 \\
Animal
& An animal crosses or obstructs the ego's path & 40 \\
Ego oncoming turn
& Ego turns across the path of opposing traffic & 38 \\
Head-on
& Ego and an opposing non-ego vehicle approach or collide front-to-front & 28 \\
Ego hitting parked vehicle
& Ego strikes a vehicle parked alongside the road & 15 \\
Non-ego door opening
& A non-ego vehicle's door opens into the ego's path & 15 \\
Ego turning to merge
& Ego turns to join traffic traveling in the same direction & 12 \\
Non-ego turning to merge
& A non-ego vehicle turns to join traffic in the ego's lane & 10 \\
Ego same-direction turn
& Ego turns across a non-ego vehicle continuing straight in an adjacent, same-direction lane & 6 \\
Ego U-turn
& Ego performs a U-turn & 6 \\
Leading non-ego U-turn
& A vehicle ahead of ego performs a U-turn & 4 \\
\midrule
Total interaction labels & & 1,661 \\
Unclear & Additional negative-only supervision & 9 \\
\bottomrule
\end{tabularx}
\caption{Interaction taxonomy and annotation counts used by the
epoch-40 retrieval model. Ego denotes the camera vehicle;
non-ego denotes another vehicle. Unclear clips are not treated
as a semantic class and participate only as negatives.}
\label{tab:interaction_annotations}
\end{table*}

\paragraph{WorldModelBench configuration.} Following \cite{seo2026stressdreamsteeringvideoworld},
we use the \texttt{vila-ewm-qwen2-1.5b} judge from
WorldModelBench~\citep{li2025worldmodelbenchjudgingvideogeneration}
to evaluate physics adherence (out of five) and commonsense scores (out of 2) of our generated videos. See the original paper \cite{li2025worldmodelbenchjudgingvideogeneration} for additional details.

\section{Annotations}
\label{app:annotations}
We developed the interaction taxonomy iteratively through manual inspection of four-second, event-centered clips. Starting with broad interaction categories, we introduced and refined labels as additional patterns emerged, then revisited earlier annotations to consolidate categories and clarify which road user initiated each maneuver. Throughout labeling, we iteratively trained retrieval embeddings to identify unlabeled clips far from previously labeled examples in cosine distance. We also used clips whose nearest neighbors spanned multiple interaction classes as anchors for preference triplets.

The resulting taxonomy comprises 21 interaction classes (Table~\ref{tab:interaction_annotations}). Clips without a clear assignment were marked unclear rather than forced into a class. The main manuscript uses "rear end" to denote "ego rear end", "cut-in" to denote "non-ego cut-in", "T-bone" to denote "ego T-bone", and "turn conflict" to denote 
"non-ego same-direction turn".

\section{Fine-grained Semantic Retrieval Evaluation}
\label{app:retrieval_evaluation}

We provide per-class retrieval evaluations on the final embedding results from Section \ref{sec:sem_retrieval}. We notice qualitatively that the categories with the worst performance tend to be categories whose moments of impact look similar to other categories: for example oncoming turns and T-bone share crash geometry, and turn-conflicts and cut-ins share similar pre-crash geometry but different road layouts. However, most classes see consistent improvements in P$@$5 when the retrieval pool expands (within-val vs within-labeled).

\begin{table*}[hbt]
    \centering
    \small
    \setlength{\tabcolsep}{2.5pt}
    \renewcommand{\arraystretch}{1.15}
    \begin{tabular}{@{}>{\centering\arraybackslash}m{.15\linewidth}>{\centering\arraybackslash}m{.055\linewidth}|*{3}{>{\centering\arraybackslash}m{\dimexpr.088333333\linewidth-2.222222\tabcolsep-.333333\arrayrulewidth\relax}}|*{3}{>{\centering\arraybackslash}m{\dimexpr.088333333\linewidth-2.222222\tabcolsep-.333333\arrayrulewidth\relax}}|*{3}{>{\centering\arraybackslash}m{\dimexpr.088333333\linewidth-2.222222\tabcolsep-.333333\arrayrulewidth\relax}}@{}}
        \toprule 
        & Metric
        & Rear-end
        & Cut-in
        & \shortstack{Ego lane\\change}
        & T-bone
        & \shortstack{Oncoming\\turn}
        & \shortstack{Turn\\conflict}
        & Off-road
        & VRU
        & Animal \\
        \midrule
        \multirow{2}{*}{\shortstack{Within-val\\Retrieval}} & P@1 & 87.5 & 62.5 & 100.0 & 100.0 & 87.5 & 75.0 & 75.0 & 87.5 & 75.0 \\
        & P@5 & 87.5 & 70.0 & 87.5 & 80.0 & 75.0 & 50.0 & 57.5 & 95.0 & 75.0 \\
        \midrule
        \multirow{2}{*}{\shortstack{Within-labeled\\Retrieval}} & P@1 & 87.5 & 87.5 & 87.5 & 100.0 & 62.5 & 75.0 & 87.5 & 100.0 & 75.0 \\
        & P@5 & 87.5 & 90.0 & 92.5 & 100.0 & 72.5 & 75.0 & 95.0 & 100.0 & 75.0 \\
        \bottomrule
    \end{tabular}
    \caption{Per-category retrieval precision (\%) of the learned embedding for retrieval within the validation and labeled sets. }
    \label{tab:embedding_per_class}
\end{table*}

\section{Architecture}
\label{app:model_architecture}

\para{Semantic Retrieval Network} The semantic retrieval network operates on the 256-dimensional representations $\hat z$ from Sec.~3.1. It contains two independently
parameterized residual blocks, each with input, hidden, and output width 256. 
Each block applies affine LayerNorm, a linear layer, GELU, dropout with probability 0.05, and a second linear layer before the identity skip addition. The second linear layer in each block is initialized to zero to ensure the embedding network begins by returning the original $\hat z$ representing the retrieval video embedding.

\para{Reference-Conditioned World Model} We initialize from a checkpoint of Cosmos3-Nano~\cite{nvidia2026cosmos3omnimodalworld} fine-tuned on nominal driving data.
The backbone contains separate reasoner and generator towers, each with 36 transformer layers of width 4096.
At each depth, a MoT layer couples their attention while retaining separate attention projections, feed-forward networks, and normalization parameters. We augment only the generator tower.
The generator receives visual history as video latents encoded by the video VAE, and driving commands as text conditioning passed through the Cosmos 3 reasoner tower. Unless stated otherwise, this base model is held frozen.

\paragraph{Reference modulation.}
A single projector is shared across all blocks:
\[
c=P(z)=\operatorname{SiLU}(W_Pz+b_P),
\]
where $W_P\in\mathbb{R}^{256\times256}$ and
$b_P\in\mathbb{R}^{256}$. 
Each transformer block has its own linear head that maps this conditioning vector into 
\[
(\gamma_{\ell,1},\beta_{\ell,1},g_{\ell,1},
 \gamma_{\ell,2},\beta_{\ell,2},g_{\ell,2}),
\]
where each vector has 4096 channels. We zero initialize these parameters to ensure that the transformer block maintains the behavior of the base model at the beginning of training. These parameters are active and trainable when the target video comes from $\nexar$ and are bypassed during training otherwise.

\paragraph{Residual MLP adapters.} At the end of each transformer block we apply
\begin{equation}
\operatorname{MLP}_\ell(r)
=U_\ell\operatorname{SiLU}(D_\ell r)
\end{equation}
where $D_\ell\in\mathbb{R}^{256\times4096}$ and we zero-initialize $U_\ell\in\mathbb{R}^{4096\times256}$.
Each block has separate parameters, shared over its generation tokens and samples. These adapters receive no explicit reference input, although their hidden-state input can already depend on the reference. They remain trainable for both samples from $\nexar$ and nominal samples from $\pai$. 

\begin{table}[t]
\centering
\small
\setlength{\tabcolsep}{4pt}
\begin{tabular}{lrr}
\hline
Component & Copies & Parameters \\
\hline
Projector: $256\!\rightarrow\!256$
& 1 & 65,792 \\
Modulation: $256\!\rightarrow\!6H$
& 36 & 227,377,152 \\
Residual MLP: $H\!\rightarrow\!256\!\rightarrow\!H$
& 36 & 75,497,472 \\
Attention LoRA (alternative)
& 36 & 61,341,696 \\
\hline
\end{tabular}
\caption{Trainable component counts. Ours uses the first three rows; Attention LoRA replaces the third row with the fourth.}
\label{tab:architecture_components}
\end{table}

\subsection{Architecture Ablations}
\label{app:architecture_ablations}

\noindent \textbf{NoMLP} removes all 36 added post-block residual MLPs. It retains the reference projector, all modulation heads, and the original backbone FFNs.

\noindent \textbf{Attention LoRA} also removes those residual MLPs while retaining reference modulation. It adds low-rank updates
$\Delta W = BA$ to the generator query, key, value, and output projections in all 36 blocks, where $A \in \mathbb{R}^{r \times d_{\mathrm{in}}}$ and $B \in \mathbb{R}^{d_{\mathrm{out}} \times r}$ are trainable.  Query/output projections are
$4096\!\rightarrow\!4096$; key/value projections are
$4096\!\rightarrow\!1024$. 
The factors are independent across projections and blocks;
$B$ is initialized to zero. Similar to the residual MLP, LoRA remains trainable for both samples from $\nexar$ and nominal samples from $\pai$. We use rank $r=64$ LoRA parameters to roughly match the number of trainable parameters to Ours (288M for AttnLoRA vs 302M for Ours).

\noindent \textbf{FullFT} retains reference modulation and all residual MLPs, and unfreezes the registered MoT network, including both reasoner and generator parameters, embeddings, normalization layers, modality projections, and output heads.

\section{Hyperparameters}
\label{app:hparam}
We list the hyperparameters for embedding model training in Table \ref{tab:embd_hparams} and world model training in Table \ref{tab:wm_hparams}. We select the semantic embedding checkpoint with the highest P$@$5 retrieval accuracy and use the final checkpoint for all world models due to the cost of fine-grained checkpoint selection.
\begin{table}[htb]
\centering
\small
\setlength{\tabcolsep}{4pt}
\begin{tabular}{ll}
\toprule
Hyperparameter & Value \\
\midrule
Optimizer & AdamW \\
Learning rate & $3\times10^{-4}$ \\
Weight decay & $10^{-3}$ \\
Gradient clipping & Global norm $1.0$ \\
Dropout & $0.05$ \\
$\tau_{\text{pref}}$ & $0.05$ \\
$\tau_{\text{supcon}}$ & $0.1$ \\
Batch Size & Full Batch \\ 
Training epochs & $50$ \\
\bottomrule
\end{tabular}
\caption{Retrieval embedding training hyperparameters.}
\label{tab:embd_hparams}
\end{table}

In Table \ref{tab:wm_hparams} we list the hyperparameters for world model training and in Table \ref{tab:inference_settings} we list the corresponding inference hyperparameters. These are held constant for all world model variants.
\begin{table}[htb]
\centering
\small
\setlength{\tabcolsep}{4pt}
\begin{tabular}{ll}
\toprule
Hyperparameter & Value \\
\midrule
Weight decay & $0.05$ \\
LR schedule & Cosine decay \\
Warmup steps & 500 \\
Minimum LR & $10^{-7}$ \\
Gradient clipping & Global norm $1.0$ \\
Learning rate & $1.5\times10^{-4}$ \\
Optimizer & AdamW \\
Global batch size & 256 \\
Noise Distribution & Waver (shift 5) \\  
Training steps & 5{,}000 \\
\bottomrule
\end{tabular}
\caption{World Model Training hyperparameters.}
\label{tab:wm_hparams}
\end{table}

\begin{table}[t]
\centering
\small
\setlength{\tabcolsep}{3pt}
\begin{tabularx}{\columnwidth}{@{}p{0.36\columnwidth}X@{}}
\toprule
Setting & Value / behavior \\
\midrule
Sampler & UniPC \\
Denoising steps & 35 \\
Timestep shift & 5.0 \\
CFG scale & 1.5 \\
CFG null branch & Original base model \\
Observed history & 9 frames over $1.6$\,s \\
Generated future & 32 frames at 5\,FPS \\
Output resolution & $736 \times 544$ \\
Text conditioning & Explicit meta actions; no CoT \\
Past ego-motion & 16 poses relative to the final history pose \\
\bottomrule
\end{tabularx}
\caption{World model inference settings.}
\label{tab:inference_settings}
\end{table}

\section{Agentic Reconstruction}
\label{app:bev_reconstruction}

Reconstructing the scenario from the generated videos is crucial for policy evaluation. Given a reconstructed simulation asset, policy evaluation can be done "log-replay" by allowing non-ego agents to replay the trajectories extracted from the world model generations. We detail this reconstruction process in this section.

\paragraph{Agent interface.}
The reconstruction agent operates on an existing simulation asset, the original driving video, and a generated counterfactual target. Gemini receives the videos and structured scene metadata, invokes the available tools, and inspects each result before selecting its next action or terminating reconstruction.

\paragraph{Scene preparation and visual evidence.}
The \texttt{prepare} tool resolves the original simulation asset, camera calibration, source timestamps, recorded ego history, and correspondences between visible vehicles and simulator actors. The \texttt{segment} tool runs SAM on the target video to produce per-frame masks, an overlay video, and mask-coverage diagnostics. These masks provide image-space evidence for fitting, which the agent then inspects to verify actor identity and account for occlusion, truncation, and segmentation errors.

\paragraph{Initial trajectory estimation.}
The \texttt{infer} tool applies the inverse dynamics model to the generated video and recorded ego history, producing an initial ego-motion estimate.
The \texttt{fit} tool combines this estimate with calibrated image-space observations to estimate the interaction actor's motion. It fits the projected geometry of a fixed-size vehicle cuboid, using segmentation and available visible-face annotations alongside soft motion regularization penalties. The optimizer seeks agreement with visual evidence of the non-ego vehicle's position and orientation, with soft motion penalties encouraging physically plausible trajectories.

\paragraph{Structured trajectory editing and smoothing.}
Following the initial estimates, the agent then begins to iteratively refine the reconstruction. The agent will inspect the initial estimate and propose timestamped position and heading edits for relevant actors. These edits are then regularized with the \texttt{smooth} tool which  penalizes deviations from the requested positions and headings while regularizing the dynamics with soft penalties. These include lateral velocity, acceleration, yaw acceleration, and reverse motion. Recorded history remains fixed, and actors outside the edit scope retain their trajectories. Unlike initial image fitting, this refinement step does not use image losses, which could otherwise undo the agent's intended correction. The \texttt{export} tool writes the resulting trajectories into a new
USDZ candidate while preserving scene content outside the edit scope.

\paragraph{Geometric preview before simulation.}
The \texttt{preview} tool produces a projected cuboid overlay on the target video and a global bird's-eye-view (BEV) video of the exported trajectories. The standalone \texttt{bev} tool additionally exposes map geometry and coordinate-alignment information.

These CPU-generated previews provide the agent a cheap sanity check before requesting an AlpaSim render. The agent compares the previews with the target video, checking the preserved history, transition into the generated future, interaction, and ending. This review can reveal unsupported lateral oscillations, incorrect heading, excessive longitudinal progress, or discontinuities without incurring neural-rendering cost.
Map information guides unobservable motion, such as an offscreen continuation of non-ego movement. 

\paragraph{Simulation rendering and replay checks.}
The \texttt{render} tool replays the exported candidate in AlpaSim and produces camera observations using the scene's calibrated sensor configuration.
The \texttt{check} tool then creates a synchronized target--render comparison, verifies the replay against the authored trajectories, and packages runtime diagnostics for review. 

\paragraph{Comparison and iterative refinement.}
After rendering, Gemini compares both the new candidate and the previously retained best candidate against the same target video. The review considers actor identity, relative position, heading, maneuver timing, occlusion ordering, stopping behavior, and preservation of unchanged scene content. After each comparison, the agent retains the candidate it judges to best match the target video. When a mismatch remains, the agent identifies the discrepancy and proposes a corrective edit. A new candidate replaces the retained best only when the comparison supports an improvement without material regressions. The loop terminates on explicit visual acceptance, exhaustion of the proposal or rendering budget of three attempts, lack of improvement, or an unsupported reconstruction.

\section{Reconstructed Trajectory Statistics}
\label{app:trajectory_statistics}

Our evaluation set contains 375 reconstructed scenarios, with overlapping reviewed tags: 127 rear-end interactions, 119 cut-ins, 35 nominal scenarios, 27 VRU interactions, 21 oncoming-traffic interactions,  16 merges, 16 turning conflicts, 14 cross-traffic interactions, 11 ego lane changes, and 10 T-bones. Scenarios may carry multiple tags and therefore contribute to more than one count.

We characterize the authored trajectories using speed, absolute longitudinal and lateral acceleration, and jerk magnitude. These quantities describe the operating speed, maneuver severity, and smoothness of the reconstructed motion. We compare each reconstruction with its original recorded trajectories over the same 6.4-second future interval, excluding the conditioning history. We report results for edited vehicle trajectories in the simulation assets, excluding VRU trajectories.

The simulation assets store timestamped vehicle positions and orientations, from which we estimate the motion statistics. We linearly interpolate planar positions and unwrapped yaw angles onto a uniform 10\,Hz time grid. A cubic Savitzky--Golay estimator fits local polynomials to positions over 11 samples spanning 1 second; their first, second, and third derivatives estimate velocity, acceleration, and jerk, respectively. Speed and jerk magnitude are the norms of the corresponding planar vectors. We smooth yaw using the same window and project acceleration along and perpendicular to this heading to obtain longitudinal and lateral components. We apply the same procedure to nominal and reconstructed trajectories for fair comparison. This procedure yields 65 samples per 6.4 second trajectory. We report their median and 95th percentile in Table \ref{tab:trajectory_statistics}.

\begin{table}[ht]
    \centering
    \footnotesize
    \setlength{\tabcolsep}{2pt}
    \renewcommand{\arraystretch}{1.15}
    \begin{tabular}{@{}lrrrr@{}}
   \toprule
   \multicolumn{1}{c}{Trajectory} &
   \multicolumn{1}{c}{\shortstack{Speed\\(m/s)}} &
   \multicolumn{1}{c}{\shortstack{$|a_{\mathrm{long}}|$\\(m/s$^2$)}} &
   \multicolumn{1}{c}{\shortstack{$|a_{\mathrm{lat}}|$\\(m/s$^2$)}} &
   \multicolumn{1}{c}{\shortstack{Jerk\\(m/s$^3$)}} \\
   \midrule
   \shortstack[l]{Ego\\(original)}
       & 8.56 (26.14) & 0.44 (1.81) & 0.08 (1.64) & 0.49 (1.88) \\
   \shortstack[l]{Non-ego\\(original)}
       & 9.27 (26.50) & 0.48 (2.11) & 0.18 (2.18) & 1.36 (6.28) \\
   \midrule
   \shortstack[l]{Ego\\(reconstructed)}
       & 7.98 (26.01) & 0.42 (2.83) & 0.06 (1.54) & 0.50 (3.61) \\
   \shortstack[l]{Non-ego\\(reconstructed)}
       & 6.60 (24.56) & 0.75 (4.19) & 0.11 (2.42) & 0.96 (6.63) \\
   \bottomrule
   \end{tabular}
    \caption{\textbf{Authored trajectory statistics.} Entries report median
    (95th percentile) over pooled actor--time samples for paired original
    and reconstructed trajectories.}
    \label{tab:trajectory_statistics}
\end{table}

These results show similar upper-tail speeds and lateral accelerations between original and reconstructed trajectories. In contrast, the 95th-percentile longitudinal acceleration increases for both ego and interaction vehicles, consistent with stronger acceleration or braking.

\section{Driving Policies}
\label{app:driving_policies}

\paragraph{Policy implementation details.}
We use the PhysicalAI checkpoints for DriveWAM and SimWAM, with SimWAM's action-only inference interface and VaVAM's optional trajectory optimizer disabled. QwenDrive SFT uses direct planning, whereas its RL expert uses reasoning planning.

QwenDrive receives four frames per camera at 2\,Hz and predicts a 5-second trajectory. DriveWAM and SimWAM use the current front-wide image and predict 4-second trajectories. BADAS 3.0 uses a 1-billion-parameter video encoder to process two seconds of footage from a single forward-facing camera and predict six candidate ego trajectories over a 6.4-second horizon.  Alpamayo models predict 6.4-second trajectories. Super receives four frames per camera at 10\,Hz, Edge uses its native 22-image history spanning 2 seconds. Both six-camera Alpamayo variants use the same route-derived navigation text, one trajectory sample, and 10 diffusion steps. All policies replan at a rate of 10Hz. 

For guided DriveWAM, Qwen3-VL-8B-Instruct generates guidance from current imagery, navigation, and past ego motion at initialization and every four simulated seconds thereafter. Guidance is reused across intervening replanning steps and no future observations are supplied. The unguided variant retains navigation text.